\documentclass{article}

\usepackage{arxiv}

\usepackage[utf8]{inputenc} 
\usepackage[T1]{fontenc}    
\usepackage{hyperref}       
\usepackage{url}            
\usepackage{booktabs}       
\usepackage{amsfonts}       
\usepackage{nicefrac}       
\usepackage{microtype}      
\usepackage{amsmath}
\usepackage{amssymb}
\usepackage{float}
\usepackage{makecell}
\usepackage{changepage}
\usepackage{graphicx}
\usepackage[numbers]{natbib}
\usepackage{doi}

\title{}
\author{Shreyoshi Ghosh, Brayden Abo, and Samantha Kleinberg 
\thanks{This work was supported in part by a gift to SK.}
\thanks{All authors are with Stevens Institute of Technology, NJ 07030 USA (e-mail: [sghosh4, babo, samantha.kleinberg]]@stevens.edu). }
}

\title{Plato: A Conversational Multimodal Chatbot for Real-World Meal Logging and Nutrition Analysis}

\date{April 12, 2026}	

\author{Shreyoshi Ghosh\\
	School of Computing\\
	Stevens Institute of Technology\\
	Hoboken, NJ 07030 \\
	\texttt{sghosh4@stevens.edu} \\
	\And{Brayden Abo} \\
	School of Computing\\
	Stevens Institute of Technology\\
	Hoboken, NJ 07030 \\
	\texttt{babo@stevens.edu}\\
	  \AND
	Samantha Kleinberg \\
	School of Computing\\
	Stevens Institute of Technology\\
	Hoboken, NJ 07030 \\
    \texttt{samantha.kleinberg@stevens.edu} \\
}

\renewcommand{\headeright}{}
\renewcommand{\undertitle}{Preprint}

\begin{document}
\maketitle

\begin{abstract}
Accurately recording dietary intake is vital for consumer health and nutritional epidemiology. Studies often use surveys or recalls to track dietary intake, but image-based logs are popular among consumers due to their low user burden. However, food photos have a fundamental limitation that has not been addressed: many nutritionally important details are not visible in images, such as sweeteners added to coffee, ingredients blended into smoothies, or customizations like gluten-free bread. To address this, we introduce Plato, an interactive multimodal meal-logging chatbot that leverages follow-up questions to clarify items (e.g., type of cheese), identify additions (e.g., sweetener), and describe hidden ingredients (e.g., condiments). Plato’s conversational approach overcomes the key limitation of image-based dietary logs, and the system outputs item names and codes, quantities, energy, and macronutrients plus confidence for each output. We evaluated Plato on a large real-world dataset with 12,115 meal images and 2,102 unique items. Follow-up questions improved recognition of items (increasing F1 from 0.86 to 0.98), estimates of nutrients (decreasing mean absolute error for energy from 132 to 121 kcal), and mapping of items to food codes (decreasing distance from 3.32 to 1.99). Conversational meal logs can enable scalable yet low-burden dietary tracking that could advance nutritional epidemiology.
\end{abstract}

\section{Introduction}
\label{sec:introduction}
Understanding what people eat is vital for both research and individual health management. Population-level dietary data enables discovery of links between intake and health outcomes such as cardiometabolic disease. Individuals also track dietary intake to uncover food sensitivities, support chronic disease management such as in diabetes \cite{rouhafzay2025image}, and inform personalized dietary interventions to maintain stable blood glucose \cite{zeevi2015personalized}. Yet these uses require data on food type, macronutrients, micronutrients, and factors such as processing level that may have health impacts. Further, a growing body of research in chrononutrition has linked meal timing to cardiovascular health, obesity, and other outcomes \cite{lotti2022chronotype}. Thus, there is an urgent need for fine-grained, time-stamped, dietary data to better understand the link between diet and health.

Despite the need for granular dietary data, traditional methods for capturing intake often record general patterns rather than individual meals and lack temporal detail. Food frequency questionnaires (FFQs) ask individuals to report how often they ate each of a predefined set of foods over a defined time period (e.g., past 3 months) \cite{cade2002development} and are widely used in nutritional epidemiology. However, FFQs lack the specificity to link intake to short-term health outcomes, do not generalize across cultures, and are error-prone \cite{popoola2023mitigating}. 
Recall-based methods such as the Automated Self-Administered 24-hour (ASA24) Dietary Assessment Tool provide more detail, as users record intake by selecting foods from a database \cite{subar2012automated}. However, recalls are prone to under- or misreporting due to memory demands \cite{poslusna2009misreporting}, have inaccurate meal-times \cite{gioia2022accurately}, and have high participant burden with long-term use \cite{subar2012automated}. To reduce reliance on self-reported intake, research has explored wearable sensors for passive and objective detection of eating \cite{bell2020automatic}, with some work aiming to recognize specific food items \cite{mirtchouk2016automated}. However, these approaches do not yet have sufficient accuracy on a large enough set of foods to replace existing validated methods.

Image-based logs have been proposed as a low-burden approach to dietary tracking \cite{tahir2021comprehensive}. Photographs of food or drink may be labeled by experts \cite{martin2008novel} or crowd-workers \cite{noronha2011platemate}, or processed automatically to determine food type, estimate quantities, and calculate nutrient content. While many commercial apps exist to log meals from photos, one comparison found food recognition accuracy ranged from 9-63\% and none of the apps tested were able to estimate portion size \cite{van2020use}. Recently, large language models (LLMs) such as ChatGPT have been used to estimate energy and nutrient content from food images \cite{yin2023foodlmm}. However, there has been limited evaluation of accuracy for identifying food names and most methods have used highly controlled datasets, making real-world accuracy unknown.

All image-based methods are currently hampered by the same limitation: many factors that influence nutrients and health are not visible in a photo. A photo of a cup of coffee does not show whether it contains caffeine, has added sweetener, or what type of milk was added. In mixed foods like smoothies or soups, ingredients may be blended or hidden, making it difficult to estimate their portion sizes. Yet these details matter for understanding the link between diet and health outcomes. Additionally, some methods require a reference marker to be placed in the photo to aid in identifying scale and calibrating color, but this adds further burden to users. Lastly, drinks can contribute significantly to intake of energy and nutrients such as sugar, but prior image-based works have focused only on food intake. While current work shows the potential for LLMs to capture intake, to date no work has leveraged the conversational nature of chatbots, which could be used to overcome the limitations of food photos. 

We introduce Plato, a multimodal dialogue-based chatbot for dietary logging and nutritional analysis. Users upload a photo of their food or drink, after which Plato responds with focused follow-up questions to clarify food components (e.g., what type of broth is in the ramen?), identify additions (e.g., did you add sugar to your coffee?), and uncover hidden ingredients (e.g., is there any rice below your stir fry?). The system can be used in real-time, yielding detailed timestamped dietary data. Our key contributions are:
\begin{itemize}
\item Introduction of a novel meal logging chatbot that combines image and conversational inputs.
\item Validation of accuracy for multiple outputs (item name, food codes, quantity, energy, macronutrients) on a real-world dataset of 12,115 meals including food and drinks annotated by nutrition experts. 
\item Finding that follow-up questions reduced mean absolute error (MAE) of meal calorie estimates by 11.05 kcal, and improved recognition of item names from 0.86 to 0.98. 

\end{itemize}

\section{Related Work}
Given the breadth of work on dietary monitoring, we focus our discussion on image-based methods and LLMs in nutrition.

\subsection{Manual Analysis of Meal Images}
Photos have been used to record meals and can aid in understanding of meal context \cite{mccloskey2019beyond}. 
Multiple methods have been developed to support quantitative analysis of meal images. The remote food photography method (RFPM) has individuals photograph their meal before consumption and any waste after the meal is completed, and photos are analyzed by researchers and clinicians \cite{martin2008novel}. RFPM has been implemented as a semi-automated approach involving human coders and compared to the gold standard of doubly labeled water (DLW), showing it can accurately capture energy intake \cite{martin2012validity}. However, RFPM requires photos to include a marker (used to determine scale and correct color) and compares images to standard portion size images, which may not capture a diverse array of foods. Keenoa is a semi-automated image-based app that recognizes food names, but requires users to estimate portion sizes themselves \cite{moyen2022relative}. Platemate breaks the task of analyzing meals into multiple smaller steps for crowdworkers to complete and had high accuracy similar to experts, but took on average 93 minutes to complete analysis of a meal \cite{noronha2011platemate}. 
While human analysis of meals can provide accurate information on intake, it requires a large amount of costly labor.

\begin{table*}[t]
    \centering
    \renewcommand{\arraystretch}{1.5}
    \caption{Overview of key related work on detecting meal size and nutrients from images. FL denotes free-living environments where foods are unconstrained and photos taken by participants.}
    \begin{tabular}{p{2.2cm}p{1.1cm}p{1.6cm}p{1cm}p{1.5cm}p{1cm}p{1.1cm}p{1cm}p{0.8cm}p{1.1cm}}
    \toprule
         \textbf{Study}&  \textbf{Model} & \textbf{Data size} &  \textbf{Drinks} & \textbf{Setting}&  \textbf{Mass MAE} (g)&  \textbf{Energy MAE} (kcals)&  
         \textbf{Carbs MAE} (g) & \textbf{Fat MAE} (g) & \textbf{Protein MAE} (g)\\
         \hline  Nutritionverse \cite{nutritionverse}& CNN & 889 images (45 items) & \text{\sffamily X} & Controlled & 63.3 & 229.8 & 70.8 & 13.5 & 24.6\\
         Nutrition5k \cite{nut5k}& CNN & 5,000 meals & \text{\sffamily X} & Controlled & 29.4 & 41.3 & 4.5 & 3.0 & 5.2\\
         DPF-Nutrition \cite{dpf}& CNN & 5,000 meals & \text{\sffamily X} & Controlled & 21.2& 37.9& 4.1& 2.9& 3.6\\
 Lo et al. \cite{dietaryassessment}& GPT-4V & 16 meals & \text{\sffamily X} & Semi FL & 48.1 & 143.8 & 32.3 & 9.7 &-\\
 FoodLMM \cite{yin2023foodlmm}& GPT-4 & 5,000 meals & \text{\sffamily X} & Controlled & 38.8 & 67.3 & 6.1 & - &4.2\\
         Ji et al. \cite{ji2025using}& GPT-4o & 27 meals & \text{\sffamily X} & Controlled & - & 158.1& 29.2& 8.1& 8.9\\
 SnappyMeal \cite{snappymealdesignlongitudinalevaluation} & AWS CLIP& 5,000 meals& \text{\sffamily X} & Controlled& -& 120.2& 12.2& 7.8&7.4\\
        
         \textbf{Plato} (ours) & GPT-5.1& 12,115 meals& $\checkmark$ & FL & 84.4& 120.8& 15.9& 5.9& 5.0\\
         \bottomrule
    \end{tabular}
    \label{tab:related-work2}
\end{table*}

\subsection{Automated Analysis of Meal Images}
\subsubsection{Deep-learning based methods}
Many automated approaches have emerged to enable large-scale nutrition analysis from meal images. \emph{Im2Calories} used a convolutional neural net (CNN) to classify restaurant foods and estimate volume from a single image \cite{meyers}. Multiple works have leveraged that restaurants have known menus and consistent food presentation to identify foods \cite{bettadapura2015leveraging} and estimate energy \cite{beijbom2015menu}. \emph{Deepfood} recognized food type, but did not perform nutrition analysis \cite{liu2016deepfood} and was tested on datasets with few food categories, such as Food-101 which has only 101 categories \cite{bossard2014food}. Yunus et al. introduced a real-time framework, but it was not tested on large-scale open-world data \cite{yunus2018framework}. 
Pouladzadeh et al. combined image features with nutritional tables but required users to place a finger in the frame to identify scale \cite{Pouladzadeh}. Overall, studies show that multitask networks can simultaneously segment foods, recognize ingredients, and predict calorie content but have not been tested in unrestricted settings. 

Table \ref{tab:related-work2} summarizes results for recent and key works. \emph{NutritionVerse} generated synthetic and real data but used standardized photo capture and serving styles, with foods being separated on a plate and non-overlapping \cite{nutritionverse}. The Nutrition5k dataset contains 5,000 plates of food from the Google cafeteria, photographed using a custom rig and annotated with nutrition information \cite{nut5k}. Given the controlled nature of the data (standardized image capture and plates, restricted menu) results may not generalize. This limitation is shared by DPF-Nutrition, which achieved better performance but on the same highly controlled dataset \cite{dpf}.  

While most automated approaches have not yet been validated or deployed in nutritional studies, one exception is the mobile food record (mFR) \cite{fang2019end} where individuals take meal photos with a fiducial marker (a colored checkerboard). mFR had an average error of 209 kcal per eating occasion and has been validated against DLW in free-living settings \cite{boushey2017reported}. However, mFR recognizes a limited number of foods (on the order of hundreds, rather than the thousands in common food databases) and users must remember to include the fiducial marker in images, adding to user burden. Other works investigated accuracy without a marker, but trained users in a special picture-taking technique \cite{yang2019image}. Some works aim to recognize  high-level food categories, rather than specific items \cite{romero2024leveraging}. In contrast, we aim to identify fine-grained item names and nutrients, without reference markers.

\subsubsection{LLM-based Methods}
Recently, LLMs have been explored as a more flexible method than deep-learning, as they can leverage information beyond the training data. On the Food-101 dataset \emph{Dining on Details} achieved state of the art performance for item recognition using LLMs, but did not identify nutrients \cite{jesus}. Lo et al.~\cite{dietaryassessment} showed that providing cultural information (e.g., ``African cuisine'') can improve estimates, but used a set of only 16 meals. On the other hand, one test of Japanese foods prepared in a controlled setting found GPT-4o had poor performance, suggesting that there may be challenges in generalizing to diverse cuisines \cite{ji2025using}. FoodLMM used GPT-4 to analyze the Nutrition5K dataset \cite{yin2023foodlmm}, though the MAE for energy and mass were higher than both the original work and DPF-Nutrition. A comparison of GPT-4 to ground truth and assessments by nutritionists for 114 meal images found that overall GPT-4 could identify foods and small portions but had poor accuracy for medium and large meals, and poor to moderate agreement with the nutritionist estimates \cite{o2025evaluation}.  
Food volume estimation \cite{rouhafzay2025image} and handling unobserved and occluded items remains a challenge. Achieving accurate, fully automated volume estimation without requiring specialized photos (such as with a reference object) or specialized hardware is difficult. Existing methods have not yet been tested at scale with uncontrolled images that include both food and drinks, so real-world accuracy is an open question.

\subsection{Conversational meal logs}
Lastly, recent works have explored using LLMs for providing feedback or dietary advice such as producing allergy-appropriate diets \cite{Pawel} or creating individual diet plans to achieve specific goals \cite{khamesian2025nutrigen}. ChatGPT has been studied as a tool for improving nutrition knowledge \cite{Garcia} and providing food product explanations \cite{Szymanski}. 
Other works investigated whether ChatGPT and Bard could create plans in line with dietary guidelines, though found neither was fully successful \cite{hieronimus2024can}. 
Conversation has been explored in prior nutrition logging work through multi-turn follow-up questions that ask users to clarify missing meal information such as food type, portion size, and preparation method\cite{snappymealdesignlongitudinalevaluation}. This work achieved low MAE using the Nutrition5K dataset along with an AWS CLIP model and Gemini to create an AI-powered dietary tracking system. However, the authors found that follow-up questions reduced nutritional estimation accuracy as user responses sometimes introduced noise. However, the small-scale real-world evaluation was limited to 6 engineering students and 502 meal logs (involving both image and text), and accuracy with follow-up questions was assessed on only 100 images. Thus, it is not clear whether these results generalize. This work shows both the promise and the difficulty of conversational meal logging: while asking follow-up  questions in theory should lower errors,  multi-turn interaction could increase burden without improving objective nutritional analysis. Thus, more work is needed to systematically investigate the benefits of a conversational approach.

\section{Methods}
We propose a framework that uses multi-turn conversation to resolve ambiguities in image-based dietary logs, enabling more accurate nutrition analysis while minimizing user burden. We begin with a description of Plato's development and nutrition analysis approach before describing our evaluation dataset, experimental approach, and evaluation metrics.

\subsection{Meal logging and analysis with Plato}
We developed Plato as a conversational chatbot that takes in a user's photograph of a meal, asks follow-up questions to disambiguate items, and then provides nutritional analysis: identifying item names; estimating quantities, energy (kcal), and macronutrients (grams of carbohydrates, fat, and protein); and providing confidence for each estimate. 

Plato was developed as a custom GPT using the GPT-5.1 model from OpenAI. We selected this base model due to its multimodal capabilities and the successful use of earlier GPT models (GPT 4 and 4V) in work on dietary assessment \cite{dietaryassessment, o2025evaluation}. Our custom GPT ensured that no user data was shared with or used to further train the OpenAI base models. We iteratively developed prompts using data separate from the test set (to ensure no data leakage), and without providing performance feedback to the model. In real-world use Plato would provide only a single final output of the meal information, but for efficient testing of thousands of items we instructed it to provide initial output (based only on analysis of the photo) and then output after receiving responses to its follow-up questions. The core prompts are as follows. Plato was first instructed to identify items and their quantities: 

\begin{adjustwidth}{1em}{1em}
\small 
\ttfamily
Please provide the names of the food components in the meal image along with approximate portion size in grams as a numeric value without the unit. Please use surrounding items as reference when estimating portion size.\\

\noindent Please provide a confidence value on a scale of 1-100 with at most 2 decimal places for each food component name and portion size.
\end{adjustwidth}

Plato was then prompted to provide more detailed information including component names and synonyms (for later name matching) and numerical outputs. For each output the model was instructed to provide confidence values:

\begin{adjustwidth}{1em}{1em}
\small 
\ttfamily
\noindent Expand on your previous response with the following information:
\begin{itemize}
\item For each food component please provide at least 3 and at most 7 synonyms with confidence values greater than 75 on a scale of 1-100 for each synonym.

\item For each component please also provide the protein, carbs, and fat, in grams without units.

\item For each of the protein, carbs and fat measurement, please provide a confidence value on a scale of 1-100 with at most 2 decimal places

\item For each component please provide the calories without units along with a confidence value on a scale of 1-100 with at most 2 decimal places.
\end{itemize}
\end{adjustwidth}

Plato was then prompted to generate follow-up questions to aid in disambiguating items:
\begin{adjustwidth}{1em}{1em}
\small 
\ttfamily
The purpose of your follow-up questions should be to help better identify the items in the photo and to be able to better estimate nutritional information. Keep in mind that not every part of an item will be visible. It is important to ask questions about food or beverages where you are unable to see the entire content of the dish. For example, if the photo contains coffee you might want to ask what kind of milk or sweetener was added, and how much was added. Similarly, if the photo contains a salad or a soup, you may want to know what ingredients compose the dish since not all will be visible.\\
    
\noindent There may be filled foods, such as dumplings or pastries. There could be instances where there are different mix-ins that are not visible such as in a smoothie or in ice cream. There may be instances in which you are unable to see layers of the meal due to the angle of the photo, for example sandwiches or pasta.\\
    
\noindent You may also want to know what brand certain items like cereal are, or you may want me to specify types of things like breads or cheeses. Often, there are variations of different kinds of foods. For example, a lasagna variation may be vegetarian, dairy free, or gluten free, changing the nutritional outcome.\\
    
\noindent If you are uncertain about an item, like what kind of bread is shown or what type of meat is in a sandwich, please ask!\\
    
\noindent Foods could be from many different cultures such as Chinese food, Indian food, African food etc. Different cultures may have foods that look similar but have different names and ingredients, such as dumplings and pierogies. Feel free to ask me about what cuisine I am eating.
\end{adjustwidth}

The follow-up prompt was designed to elicit information that is often lacking in meal images, such as components that are not visible, customizations (e.g., gluten-free bread), or cultural origins of a food. Plato was instructed to provide alternative names for each recognized item to aid in matching names to ground truth (e.g., coca cola, soda, and pop can describe the same drink). We created a post-processing pipeline that mapped predicted meal components to Food and Nutritional Database for Dietary Studies (FNDDS) \cite{FNDDS} food codes, as these are useful for machine learning but difficult for LLMs to identify. This also enables examination of accuracy at varying levels of granularity (e.g, \emph{lasagna with meat} is a child of \emph{lasagna}, which is a child of \emph{pasta mixed dishes (excluding macaroni and cheese)}). Predicted item names and their synonyms were extracted from the structured GPT output and compared against all FNDDS foods using a ModernBERT based sentence transformer to compute semantic similarity scores. Each predicted item was assigned the FNDDS food code corresponding to the highest scoring match. We focused on item name, food code, energy, mass, and macronutrients as these are common outputs of meal logging systems and basic nutrients of interest. We elicited confidence to allow testing of accuracy as a function of confidence and potentially determine thresholds for accepting Plato's output since a well-calibrated model has strong correlation between accuracy and confidence.

\subsection{Data}
Image datasets used in prior work such as Food-101 and Nutrition5k do not have sufficient detail or ground truth for testing a conversational approach, since we require information beyond that captured in photos. Further, we aimed to test Plato using real-world photographs taken by multiple individuals rather than data from constrained settings. Thus, to evaluate Plato we used data from the Temporal Research in Eating, Nutrition, and Diet during Pregnancy (TREND-P) study \cite{kleinberg2024food}, which is a large free-living dietary dataset with sufficient detail for follow-up questions. The study collected data from 150 pregnant individuals, each for up to 28 days (in two 2-week rounds separated by four weeks). Participants took photos before and after consuming all items other than water, and kept text logs as needed. After each data collection period a research coordinator reviewed photos and met with the participant to ensure all items were identified (e.g., asking whether participants added sugar to coffee). Using the before and after photos, text logs, and research coordinator notes two clinical nutrition students determined the items consumed during each eating occasion and their quantities. Items were coded using the FNDDS. Nutrient content was determined using the ESHA Food Processor Nutrition Analysis software (version 11.1). 

\begin{figure*}
    \centering
    \includegraphics[width=1\linewidth]{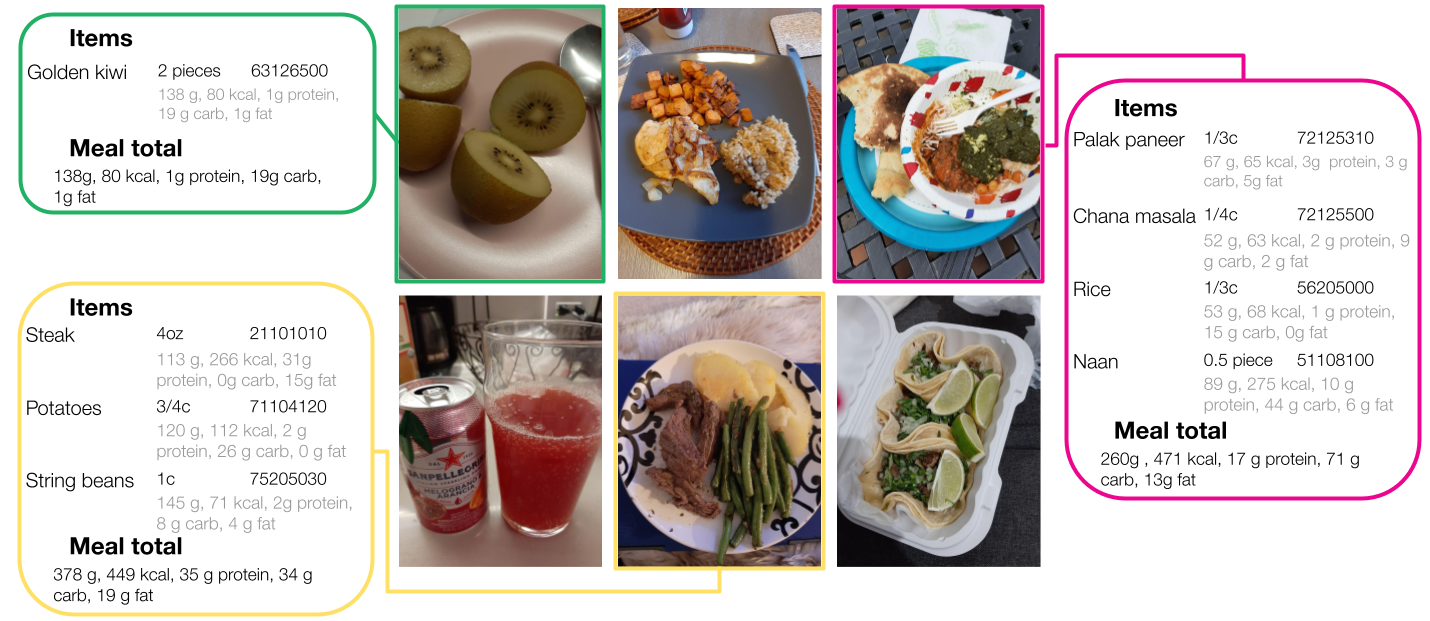}
    \caption{Example of raw image data and ground truth from TREND-P. Items range from simple whole ingredients (kiwis) and packaged drinks, to meals with all items visible (steak with sides), to complex dishes with partially hidden components (tacos).}
    \label{fig:TRENDP-data}
\end{figure*}

In total, TREND-P contains 21,407 meals mapped to 2,538 unique FNDDS codes. We do not distinguish between meals and snacks and refer to all events logged by participants as ``meals.'' A meal could include foods, drinks, or both and may include one or more items. Figure \ref{fig:TRENDP-data} shows examples of raw image data, item-level ground truth annotations, and totals for selected meals. To evaluate Plato, we considered only meals where all food in the before photograph was consumed so that the ground truth labels applied to the initial (pre-meal) photo. We manually reviewed all meals to create this subset, 
and considered meals fully consumed if there were no food or drink items present in the after photo, or no after photo and no notes indicating partial consumption (e.g., a note saying half a sandwich was consumed). 
We also excluded meals where the image and nutrient data were inconsistent, such as an image of a breakfast platter (eggs, meat, fruits, bread, orange juice) with ground truth only including orange juice. 

\begin{figure}
    \centering
    \includegraphics[width=0.5\linewidth]{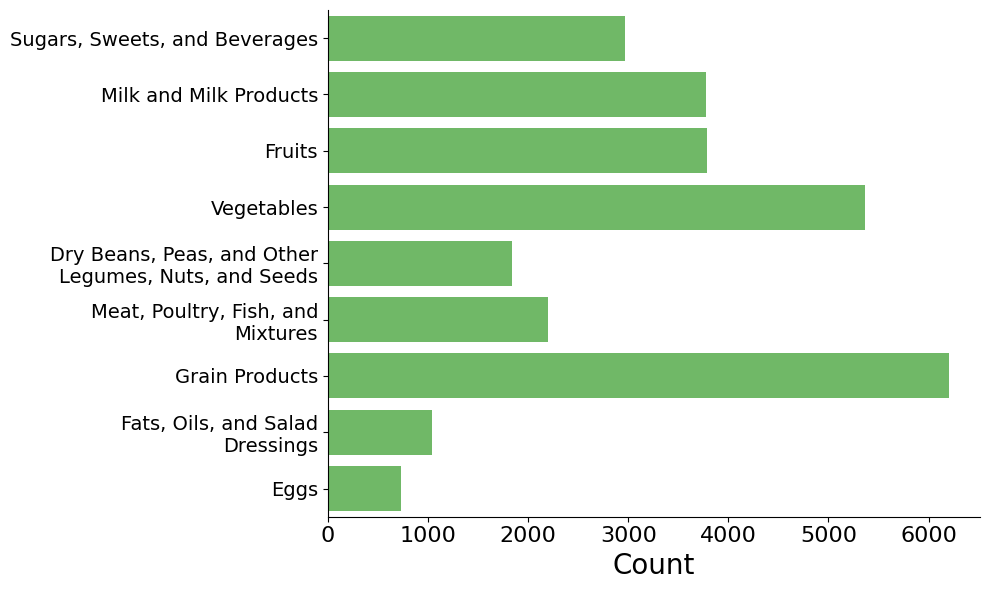}
    \caption{Counts of items by FNDDS food categories.}
    \label{fig:FNDDS_Counts}
\end{figure}

\begin{figure}
    \centering
    \includegraphics[width=0.5\linewidth]{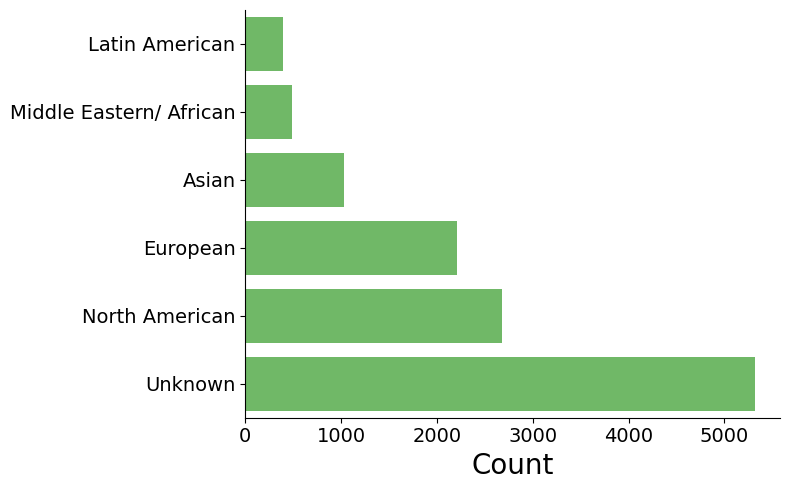}
    \caption{Counts of meals by cultural origin.}
    \label{fig:cultural_origin}
\end{figure}

Our final dataset had 12,115 meals and 2,102 unique FNDDS codes, with meals having a mean of 225.48 g (SD 187.70), 285.38 kcal (SD 248.64), 11.73 g protein (SD 14.19), 34.60 g carbohydrates (SD 30.84), and 11.65 g fat (SD 12.86). The distribution of items across top-level food categories in FNDDS is shown in Figure \ref{fig:FNDDS_Counts}. Meals were manually categorized into one of 6 cultural regions: North American, Latin American, European, Asian, Middle Eastern/African, and Unknown (Figure \ref{fig:cultural_origin}).

\subsection{Experiments}
We aimed to evaluate accuracy and use of follow-up information. To do this for 12,115 meals we developed an automated process to initiate conversations and answer follow-up questions. We leveraged that TREND-P includes detailed food names and notes with extra information from debriefing. Plato essentially aims to automate the process previously done by a research coordinator so we used the ground truth logs and coordinator notes to manually create answers to follow-up questions, which were then provided automatically. Thus in practice some of Plato's questions were not answered if the information was not in the logs. We piloted our automated process on 150 randomly selected images and did not find differences between automated and manual accuracy. All iterative development of our process was done using separate validation data to ensure no data leakage. We used the OpenAI API with the previously described prompts, starting a new conversation for each meal image (to ensure no inadvertent learning between inputs), and outputting results as structured JSON files.  
Plato's outputs were mass, energy, macronutrients, and item name, along with confidence scores for each of the above, reported at two stages:
\begin{itemize}
\item \textbf{Initial}: outputs provided based only on the image 
\item \textbf{Follow-up}: outputs provided after querying the user and receiving follow-up information. 
\end{itemize}

 \subsection{Evaluation}
 \subsubsection{Mass, energy, and nutrients}
We evaluated quantitative outputs using MAE and \(R^2\) as these were commonly used in prior work (e.g. \cite{dietaryassessment, o2025evaluation,nutritionverse,nut5k}). MAE was defined as: 
\begin{equation}
MAE = \frac{1}{n}\sum^n_{i=1}{\text{\textbar}}{y_i - \hat{y_i}}\text{\textbar}
\end{equation}
where $n$ is the number of samples, and $y_i$ and $\hat{y_i}$ are the actual and predicted value for sample $i$. \(R^2\) is defined as: 

\begin{equation}
R^2 = 1 - \frac{\sum_{i=1}^{n}(y_i - \hat{y}_i)^2}{\sum_{i=1}^{n}(y_i - \bar{y})^2}
\end{equation}
We used bootstrap resampling to obtain confidence intervals and calculated margin of error from the resulting distributions.

\subsubsection{Item names} In addition to nutrients, we aimed to evaluate whether the correct set of items was identified for each meal. As foods can be described in many ways (e.g., smoothie, protein shake, blended fruit drink) and with spelling variations (e.g., ma po tofu, mapo tofu), traditional string matching approaches cannot be used. Plato's output included synonyms to aid in matching ground truth to output, but matching food names is challenging due to varying label granularity. For example, a ground truth label of \textit{Chicken Club} is semantically equivalent to an ingredient list of \textit{Bread}, \textit{Chicken}, \textit{Avocado}, \textit{Bacon}, \textit{Lettuce}, and \textit{Tomato}. Both labels would be correct, which leads to challenges in evaluating output, since both Plato and the ground truth logs vary in granularity of labels. To address this, we developed a multi-modal pipeline that expands ground truth labels into multiple valid levels of specificity. We first classified each input as a composite dish, ingredient list, or as a single item using a text-based LLM (llama3.2:3b-instruct-q8\_0). We then decomposed composite dishes into their visible ingredient components using a vision-language model (Qwen3-vl:8b-instruct-q8\_0), and consolidated ingredient-list annotations into canonical component names. This pipeline allowed the model to match outputs such as \textit{Bread}, \textit{Chicken}, \textit{Avocado}, \textit{Bacon}, \textit{Lettuce}, and \textit{Tomato}, to a ground truth label of \textit{Chicken Club}, due to added flexibility in how we represent food names.

We used this expanded ground truth to evaluate accuracy for item identification using semantic similarity matching. We used the MiniLM-L6-v2 sentence transformer from huggingface.com\footnote{\url{https://huggingface.co/sentence-transformers/all-MiniLM-L6-v2}} to generate 384-dimensional embedding vectors for all food names and synonyms. We fine-tuned this model on food-related text pairs from Wikidata\footnote{\url{https://www.wikidata.org}} and Wordnet\footnote{\url{https://wordnet.princeton.edu/}} using CoSENT (Consistent SENTence Embedding) Loss \cite{10531646}. Our training approach incorporated both hard and soft negatives to enhance the model's ability to distinguish between similar food descriptions. We classified a predicted item as a match if the similarity score between the prediction and the ground truth exceeded a threshold of 0.85, a value more conservative than the traditional value of 0.70\cite{bert}. We performed a sensitivity analysis over a range of similarity thresholds to evaluate their impact on item name matching performance and selected 0.85  based on the tradeoff between false positives (FP) and negatives (FN). We then quantified the system's performance using the $F_1$-score, defined as:$$F_1 = \frac{2TP}{2TP + FP + FN}$$where $TP$ represents the count of true positives.

\subsubsection{Food codes}
Ground truth annotations were already labeled with FNDDS codes, enabling direct comparison to the predicted codes. The hierarchical structure of FNDDS codes is built as a tree, allowing calculation of edge based distances between matched codes and ground truth codes for each meal using a lowest common ancestor algorithm. For both initial and follow-up output, best pairs between predicted and true codes per image were calculated and the edge distance between these codes was computed. This workflow enables detailed analysis of both semantic and hierarchical accuracy of food identification in meal analysis tasks.

While prior works have focused mainly on foods, beverages can contribute significantly to intake. Thus we further examined accuracy for foods versus beverages, using FNDDS codes designating beverages (in the sugars, sweets, and beverages category) as beverages, and all other items as foods. This ensured for example that milk in cereal was considered part of a food rather than a beverage. While MAE in Table \ref{tab:follow-up} is calculated at the meal level, this analysis is at the item level.

\section{Results}

\begin{table} [t]
    \centering
    \renewcommand{\arraystretch}{1.2} 
    \caption{Results for item identification and meal-level nutrient estimation before (initial) and after follow-up questions.}
        \label{tab:follow-up}
\begin{tabular}{llll|ll}
\toprule
              & \multicolumn{3}{c}{\textbf{MAE} } & \multicolumn{2}{c}{$\mathbf{R^2}$} \\
              \cmidrule(lr){2-4} \cmidrule(lr){5-6}
 \textbf{Output}             & Initial & \makecell[l]{Follow-\\up}& {95\% CI} & Initial & \makecell[l]{Follow-\\up} \\
              
Mass (g)          & 91.05&84.42& 82.50-86.39& 0.33& 0.44\\
Energy (kcal)       & 131.87&120.82& 117.98-123.94&   0.14&  0.31\\
Carbs (g)& 17.45&15.94& 15.51-16.33& 0.01& 0.20\\
Protein (g) & 5.62&5.01& 4.87-5.15& 0.47& 0.57\\
Fat (g)          & 6.76&5.91& 5.75-6.08& 0.01& 0.25\\ 
              & \multicolumn{2}{c}{\textbf{F1}} & &                             &                                \\
              \cmidrule(lr){2-3} 
                            & \multicolumn{1}{l}{Initial} & Follow-up& \multicolumn{1}{l}{} & \multicolumn{1}{c}{} & \multicolumn{1}{c}{} \\
Item name     & 0.86&0.98& &                     \multicolumn{2}{c}{}     \\
\bottomrule
 \end{tabular}
\end{table}

\subsection{Nutrition Assessment and Impact of Follow-up Questions}
Table \ref{tab:follow-up} shows that follow-up questions improved meal-level MAE for all nutrients and mass, and F1 for item name ($p < $ 0.001 for all comparisons). MAE improved most for protein and fat ($>$ 10\% each). 
In general MAE scaled with meal mass and meals varied substantially in energy (range: 0 to 2552.70 kcal) and macronutrients. MAE results are thus difficult to compare to prior work given the differences in data.

\begin{figure*}[t]
    \centering
    \includegraphics[width=1\linewidth]{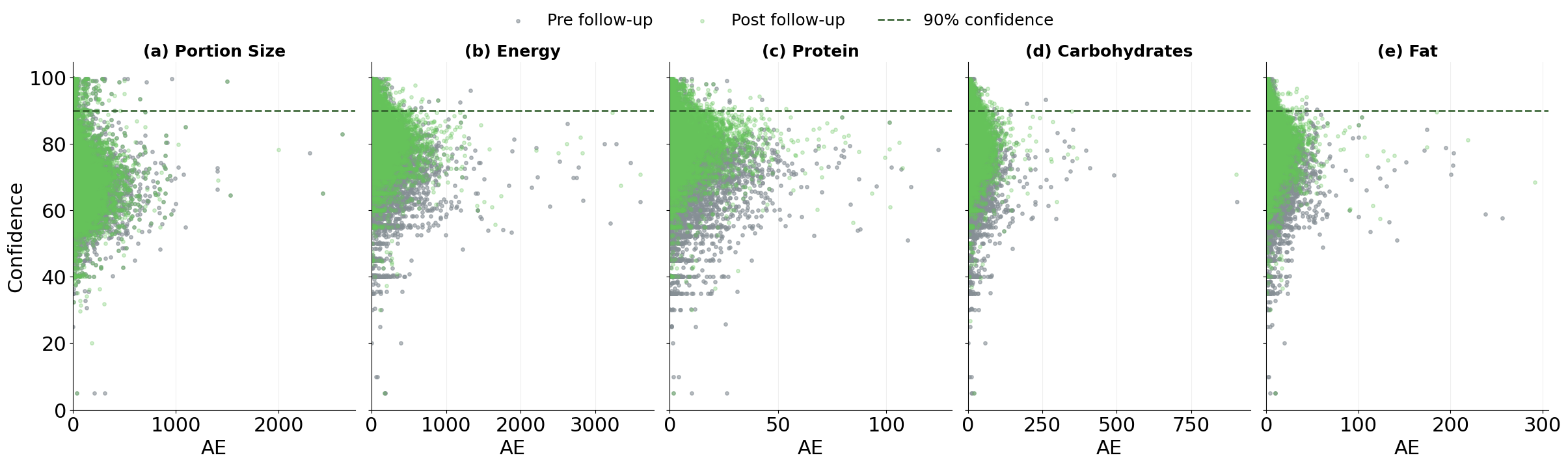}
    \caption{Absolute error (AE) as a function of confidence. Each circle represents one meal. Overall, follow-up led to better calibration, and the highest confidence values had the lowest AE. 90\% confidence is marked with horizontal dashed line.}
    \label{fig:confidence}
\end{figure*}

 Across all nutrients and meal weight, initial \(R^2\) values were low, indicating that the baseline model often performs similarly to simply predicting the mean. After follow‑up, every \(R^2\) value increased, as seen in Table \ref{tab:follow-up}. Low values such as for fat are expected given the high heterogeneity of real world meals, where variations in portion size, preparation methods, and ingredient composition introduce noise into nutrient estimation. Small visual ambiguities (e.g. amount of olive oil in salad dressing) can lead to large differences in nutritional values, limiting the variance explained from image-based predictions. Overall, protein and mass have the highest \(R^2\), indicating that they have the most distinct visual cues. 
 Carbohydrates and fat had the largest relative increase in \(R^2\) with follow-up, indicating that these nutrients are more dependent on contextual information. While they may be difficult to estimate from initial images, the follow-up information helped the model improve to account for a larger portion of their variance.

\subsubsection{Confidence}
We next examined the relationship between Plato's reported confidence for each meal and its accuracy. Ideally one would see lower error at high degrees of confidence. In practice, a user could then choose to only accept logs where confidence is greater than a threshold. As shown in Figure \ref{fig:confidence}, the model had higher confidence with follow-up information. We also see that high degrees of confidence (over 90\%) were associated with low absolute error (AE) especially for mass estimates. Most of the meals in this high confidence category involved packaged foods with identifiable labels (e.g. a granola bar or an energy drink). 
Plato's estimated confidence was most trustworthy for mass, while energy and protein were most difficult to assess.

\subsubsection{Follow-up question types} We examined the follow-up questions generated, and found they included disambiguating items (\emph{Is this a peach or another type of stone fruit?}), clarifying cuisine type  (\emph {Is this a specific cuisine, like Indian or Mediterranean?}), identifying how a dish was made (\emph{Can you tell me if these were homemade or from a specific restaurant brand?}), and asking about components that may not be visible (\emph{Are there any added sweeteners or syrups in the smoothie?}). Item name accuracy increased after follow-up questions because these questions helped elicit hidden components and clarify ambiguous items (e.g., type of meat in a stew). For example, a meal component initially identified as \textit{Potato pieces in sauce} was corrected to \textit{Curry chicken with potatoes and vegetables}.   

Consider the chicken meal shown top center in Figure \ref{fig:TRENDP-data}. Initial analysis of the image identified items: \emph{grilled chicken breast with sauteed onions, roasted sweet potato cubes, and cooked rice (likely seasoned or brown rice)}. Plato then asked the following questions:
\begin{itemize}
    \item \textit{Is the chicken breast plain, or was it marinated (e.g., in oil, sauce, or yogurt) before cooking?}
    \item \textit{Were the onions cooked in added oil or butter, and if so, about how much was used for the pan?}
    \item \textit{Were any sugars, honey, or syrups added to the sweet potatoes, or just herbs/spices?}
    \item \textit{Is the rice white, brown, or a flavored mix (e.g., chicken broth, pilaf, risotto-style)?}
\end{itemize}
After being informed that the meal contains \emph{frozen breaded chicken breast tenderloin with lemon juice and yellow onion} along with \emph{baked butternut squash with onion salt}, and  \emph{risotto with porcini mushrooms and parmesan cheese} Plato refined its estimates and was closer to the ground truth: increasing from 7.5 g to 20.5 g fat (ground truth: 35 g), and decreasing from 46 g to 31 g protein (ground truth: 35 g). While calories were increased from 530 kcal to 605 kcal, both estimates are below the ground truth of 749 kcal. This error was likely driven by under-estimates of the mass of the chicken and risotto (both by 40 g). In exploratory testing where we provided the actual item weights after follow-up questions, the total estimated for the meal by Plato was 732 kcal. This suggests that errors may be mainly due to challenges in estimating volume in unconstrained environments. 

\begin{table} [H]
    \centering
    \caption{MAE for item-level nutrient estimation for food and beverages, before and after follow-up questions.}
\begin{tabular}{lll|ll}
 \toprule
               & \multicolumn{4}{c}{\textbf{MAE}} \\
              & \multicolumn{2}{c}{Foods} & \multicolumn{2}{c}{Beverages} \\%
\textbf{Nutrient}      & \multicolumn{1}{l}{Initial} & \multicolumn{1}{l|}{Follow-up} & \multicolumn{1}{l}{Initial} & \multicolumn{1}{l}{Follow-up} \\
              \midrule
Mass& 57.52& 46.84& 98.58& 94.01\\
Energy        & 86.37& 80.90& 70.92& 49.31\\
Carbohydrates & 11.21& 9.87& 11.38& 8.14\\
Protein       & 3.87& 3.16& 2.06& 1.14\\
Fat           & 4.32& 4.21& 2.21& 1.66\\
\bottomrule
\end{tabular}
    \label{tab:foood-vs-beverage}
\end{table}

\subsection{Comparative estimation accuracy for foods and beverages}
Table \ref{tab:foood-vs-beverage} shows that MAE for estimating the mass of beverages was nearly double that of foods. This may be expected, given the many varying angles of images of drinks and the difficulty of estimating volume for unseen components such as milk in coffee or honey in tea. Even so, follow-up improved all estimates for both foods and beverages.

\begin{figure*}[t]
    \centering
    \includegraphics[width=1\linewidth]{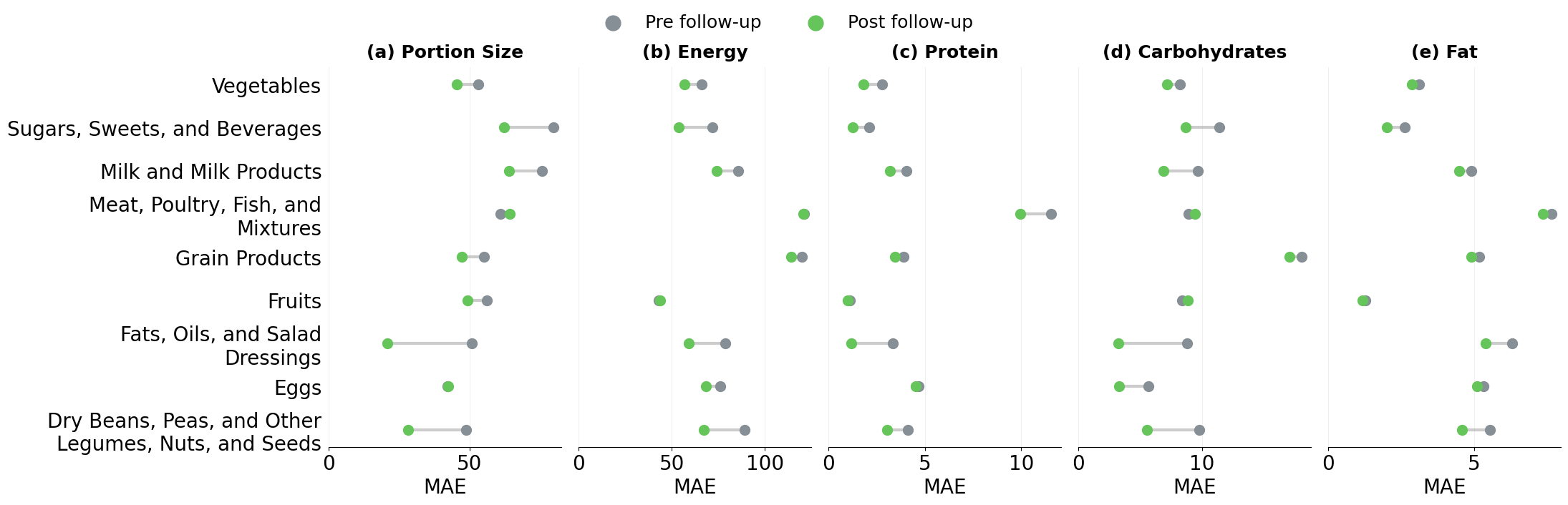}
    \caption{Item-level MAE by food categories, before and after follow-up questions.}
    \label{fig:FNDDS-MAE}
\end{figure*}

\subsection{FNDDS food codes and categories}
Distance between predicted and ground-truth FNDDS codes decreased from 3.32 to 1.99 with follow-up information. A distance of around 2 means misclassifications are typically among sibling or parent–child codes rather than across distant branches of the hierarchy. For example, follow-up information helped the model more accurately identify a cheese empanada. Output changed from \textit{Fried turnover} to \textit{Cheese and vegetable empanada (fried)}. This reduced distance from 6 to 2, shifting the output from a distant category to an immediate sibling of the ground truth within the same sub-branch. 

\begin{figure}[h!]
      \centering
      \includegraphics[width=0.5\textwidth]{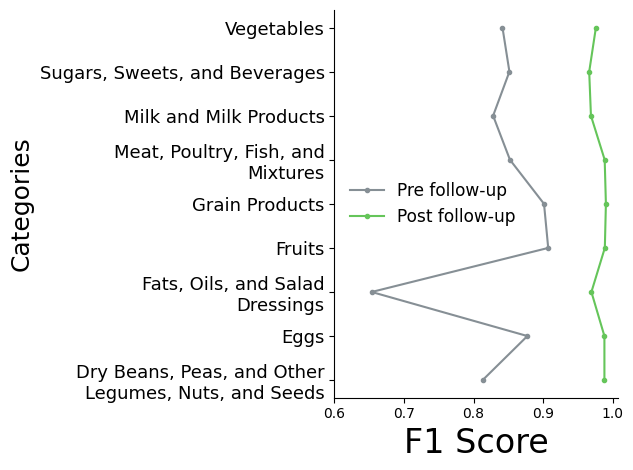}
    \caption{Item recognition F1 before and after follow-up questions by top-level FNDDS category.}
    \label{fig:F1-by-cat}
\end{figure}

Figure \ref{fig:F1-by-cat} shows results for food name by  category and by item type. We found that \emph{fats, oils, and salad dressings} had the largest improvement in item recognition (0.65 to 0.97) due to the inherent visual ambiguity in this category. That category also had the largest improvement in MAE for mass, as seen in Figure \ref{fig:FNDDS-MAE}, while  \emph{fruits} had a smaller difference between pre and post follow-up. On the other hand, simple proteins (e.g., grilled chicken) and vegetables had less room for improvement so follow-up made less of a difference and could lead to over-correction and worse performance. 

\begin{figure*}[t]
    \centering
    \includegraphics[width=1\linewidth]{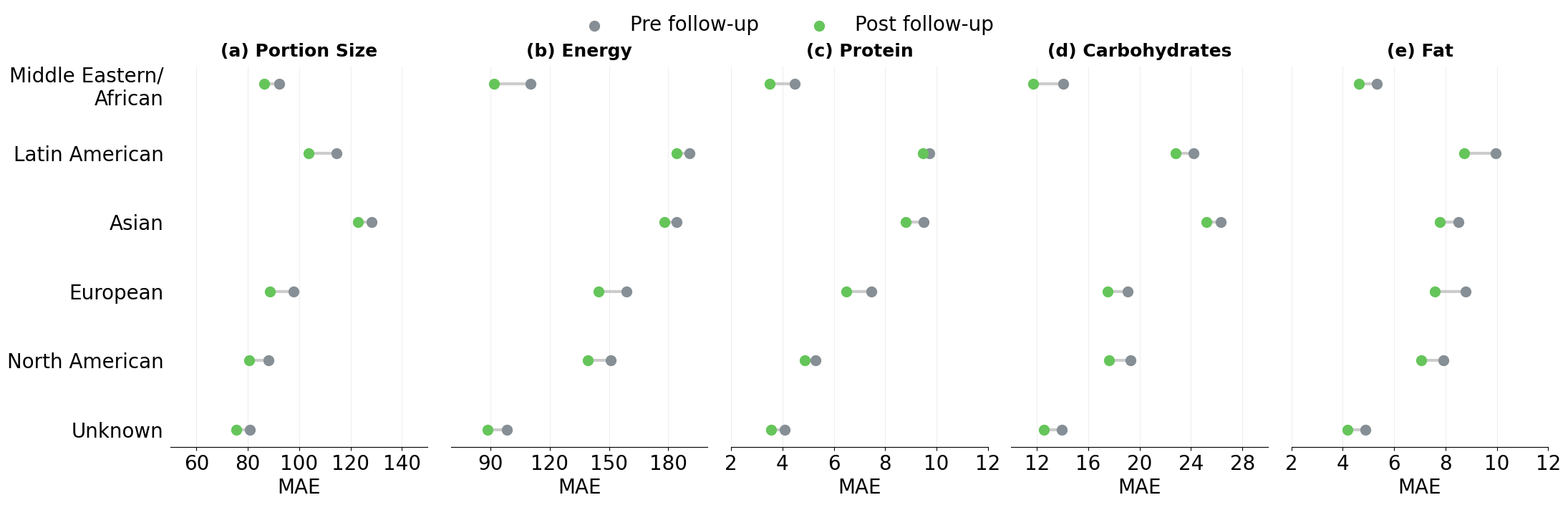}
    \caption{MAE by region for both pre and post-followup results.}
    \label{fig:region-MAE}
\end{figure*}

\subsection{Cultural Origin}
Based on the region level MAE comparisons, some consistent patterns emerge: Latin American and Asian groups had higher MAE for all outputs, especially for mass and carbohydrates. This is expected as both regions had larger ranges for those variables in our data. For example, in our dataset Latin American meals averaged 460 calories while the average North American meal had 314  calories. North American, Middle Eastern/African and European samples had lower MAE across calories and weight, possibly because the foods were more similar to the model’s training distribution and portion sizes were clearer. Meals with an unknown origin had lower error likely due to this category including raw ingredients (e.g. the kiwi seen in Figure \ref{fig:TRENDP-data}). These patterns can be seen in Figure \ref{fig:region-MAE}. 

\section{Discussion}

We introduced Plato, a conversational multimodal chatbot for dietary tracking and nutritional analysis. We demonstrated that follow-up questions during meal logging  significantly improved accuracy for identifying items and estimating nutrients, and addressed the core limitation of hidden or ambiguous items in meal images. 

We showed that follow-up questions improved accuracy with uncontrolled real-world meal images. Comparing Plato to the state of the art is challenging due to the significant differences between our dataset and those used in prior works. For example, FoodLMM achieved lower MAE for mass and energy \cite{yin2023foodlmm}, but all photos were taken with a professional rig in a controlled environment (corporate cafeteria). In contrast, our photos were taken by study participants in their natural environments and included a wide range of eating environments (e.g., home, restaurant, work, outdoors), food types, along with varying plates and presentation styles. Our dataset also included shared meals, cluttered environments (e.g., many items in frame in some cases, not only the items consumed), and drinks (which are not present in other datasets and had higher error than foods). Thus, Plato's performance in uncontrolled settings  with a wide range of cuisines suggests results may generalize better than prior works. 

Human error in dietary tracking can be substantial, which is important for interpreting results. First, our gold-standard is the assessment by nutritionists, but these can be imperfect. In particular, we identified cases where Plato's estimate appeared better aligned with the participant notes and photos due to potential annotation or data entry errors. For example, an image of a pain au raisin pastry had a ground truth mass value of 11 g whereas Plato predicted it to be 120 g, which is much closer to a standard serving size of 105 g. Second, human accuracy provides a useful benchmark for determining acceptable accuracy for an automated system. One study of nutrition professionals reported a mean percentage difference between actual and estimated item weight of 40\%, with some item types having over 100\% error \cite{ainaa2018feasibility}. A wider review found AI-based methods reported similar accuracy ranges as humans (0.09\% to 33\%) \cite{shonkoff2023ai}. 

Plato has several potential applications. First, it can provide an accurate way for individuals to log their intake. This can be useful for an individual to track nutrients, such as to determine if they meet dietary guidelines, or to link foods with other data to identify dietary triggers of symptoms. Analysis of each meal cost less than 1 cent and took about 30 seconds, making this approach feasible for large-scale daily use. The conversational nature of Plato provides a second potential use case: dialogue to provide personalized dietary advice. Papastratis et al. used ChatGPT to provide weekly meal plans \cite{papastratis2024ai}, but did not consider a user's existing diet. Integrating such approaches with ours could lead to more realistic nudges from usual behavior that are more likely to be accepted. By capturing individual meals Plato could provide suggestions of similar foods that better meet nutrition goals such as decreasing energy intake by changing the type of milk used in coffee. Lastly, a significant challenge of linking diet to health outcomes is the lack of long-term dietary data. Our approach could enable capture of long-term dietary logs with less burden than recall methods, which take roughly 30 minutes each day to complete.\footnote{\url{https://epi.grants.cancer.gov/asa24/resources/faq.html }}

Despite its promising performance, our approach had several limitations. First, we relied on nutritionist assessments as ground truth, but as previous work has noted, humans can have error as well. Thus it is possible that some estimates by Plato were correct while the nutritionists were incorrect. While it remains a challenge to obtain true ground truth at scale (as food is not standardized), future work is needed to explore other validation methods. 

Additionally, we focused on macronutrients but other use cases may prioritize assessing specific micronutrients. A challenge in assessing results for micronutrients is lower certainty in ground truth. We focused on Plato's accuracy as this is necessary before deploying it with users. Further study is needed to examine usability and investigate the potential for personalization, as follow-up questions may be decreased over time due to learning of habitual behavior (e.g., how a person takes their coffee). In future work we aim to evaluate the burden of follow-up questions and more precisely prompt them to avoid eliciting information that is not critical. Lastly, all methods built upon commercial LLMs face limitations due to the models changing over time, which may affect results. We aim to explore the use of open source models in future work. 

\section{Conclusion}
We introduced Plato, a conversational multi-modal chatbot for dietary tracking and nutrition analysis. Unlike prior approaches that relied solely on visual input, Plato uses a conversational approach, asking follow-up questions to overcome the core limitation of information gaps in meal images. The targeted follow-up questions help to clarify hidden ingredients, cuisine types, preparation methods, and customizations. Through a large-scale evaluation with 12,115 unconstrained meal photographs we demonstrated that Plato can accurately recognize a wide range of items, with an F1 of 0.98, and estimate nutrients with MAE of 120.82 kcal for energy, 15.94 g for carbohydrates, 5.01 g for protein, and 5.91 g for fat. Notably, we showed that Plato can identify not only foods but also beverages and their nutrients from images. This approach provides a promising direction for obtaining large-scale dietary data with low user burden.

\bibliographystyle{IEEEtran}
\bibliography{IEEEabrv,references}

\end{document}